\documentclass[runningheads]{llncs}
\usepackage[T1]{fontenc}
\usepackage{newtxtext}       %
\usepackage[varvw]{newtxmath}       
\usepackage{graphicx,verbatim}
\usepackage{multirow, array}
\usepackage{newfloat}
\usepackage{listings}
\usepackage{booktabs}
\usepackage{bbding}
\usepackage{caption}
\usepackage{subcaption}
\usepackage{hyperref}

\usepackage{amsmath,amssymb,amsfonts}
\usepackage{enumitem}  
\usepackage{comment}

\begin{document}
\title{GMPP: Geometry-Aware Multi-Prototype Prompting for Training-Free Cross-Domain One-Shot Medical Image Segmentation}
%
%

\author{Chuang Jia\inst{1}\orcidID{0009-0002-8008-8761} \and
Jian Xue\inst{1}\orcidID{0000-0002-9460-802X} \and
Xiuyuan Zhu\inst{1, 4}\orcidID{0009-0003-1657-2994} \and
Shun Mao\inst{1, 4}\orcidID{0009-0007-2985-2070} \and
Zihao Huang\inst{1}\orcidID{0009-0005-9897-4958} \and
Meng Yang\inst{3}\orcidID{0000-0002-4339-0411} \and
Ke Lu\inst{1, 2, }\textsuperscript{\Envelope}\orcidID{0000-0003-0176-3088}
}
\authorrunning{Jia et al.}
\institute{University of Chinese Academy of Sciences, Beijing 100049, China \\ 
\email{\{jiachuang21,zhuxiuyuan22,maoshun22,huangzihao24\}@mails.ucas.ac.cn} \\
\email{\{xuejian,luk\}@ucas.ac.cn} \and
Peng Cheng Laboratory, Shenzhen 518055, China \and
State Key Laboratory of Complex Severe and Rare Diseases, Peking Union Medical College Hospital, Beijing 102602, China, 
\email{yangmeng\_pumch@126.com} \and 
State Key Laboratory of Communication Content Cognition, Beijing 100733, China \\
}
  
\maketitle  
\begin{abstract}
Cross-domain one-shot medical image segmentation aims to delineate anatomical structures in unseen target domains using one annotated support example. Existing methods commonly require medical source-domain training, whereas training-free approaches must overcome the natural-to-medical gap of foundation models, which can impair support representations and prompt selection. We propose Geometry-Aware Multi-Prototype Prompting (GMPP), integrating frozen DINOv2 and Segment Anything Model (SAM). GMPP fuses intermediate DINOv2 layers for transferable structural features. Adaptive regional prototypes are constructed by clustering support foreground tokens in a graph-diffused space and averaging the original features within each cluster. The resulting query prior guides two independent SAM prompts: a top-1 point for localization and a support-area-guided box for extent estimation. The smallest-area multimask candidate is retained for each prompt, and inside--outside DINO contrast selects the final mask without additional learned modules. Experiments on three public benchmarks demonstrate state-of-the-art performance without training, fine-tuning, or target-specific parameter selection. The source code is available at \url{https://github.com/Mentholatum/GMPP}.


\end{abstract}
\section{Introduction}
Medical image segmentation is essential for diagnosis and treatment planning, but fully supervised models\cite{ronneberger2015u,cao2021swin,chen2024transunet,U-Mamba} require extensive annotations and often generalize poorly across domains. Few-shot medical image segmentation (FSMIS) \cite{9709261,HANSEN2022102385,lin2023few,zhu2023few} reduces this burden using limited annotated support examples, but does not ensure robustness to substantial domain shifts. Cross-domain one-shot medical image segmentation (CD-OSMIS) addresses this issue by segmenting an unseen target domain using only one annotated support image.

\begin{figure}[tbp]
    \centering
    \includegraphics[width=0.85\textwidth]{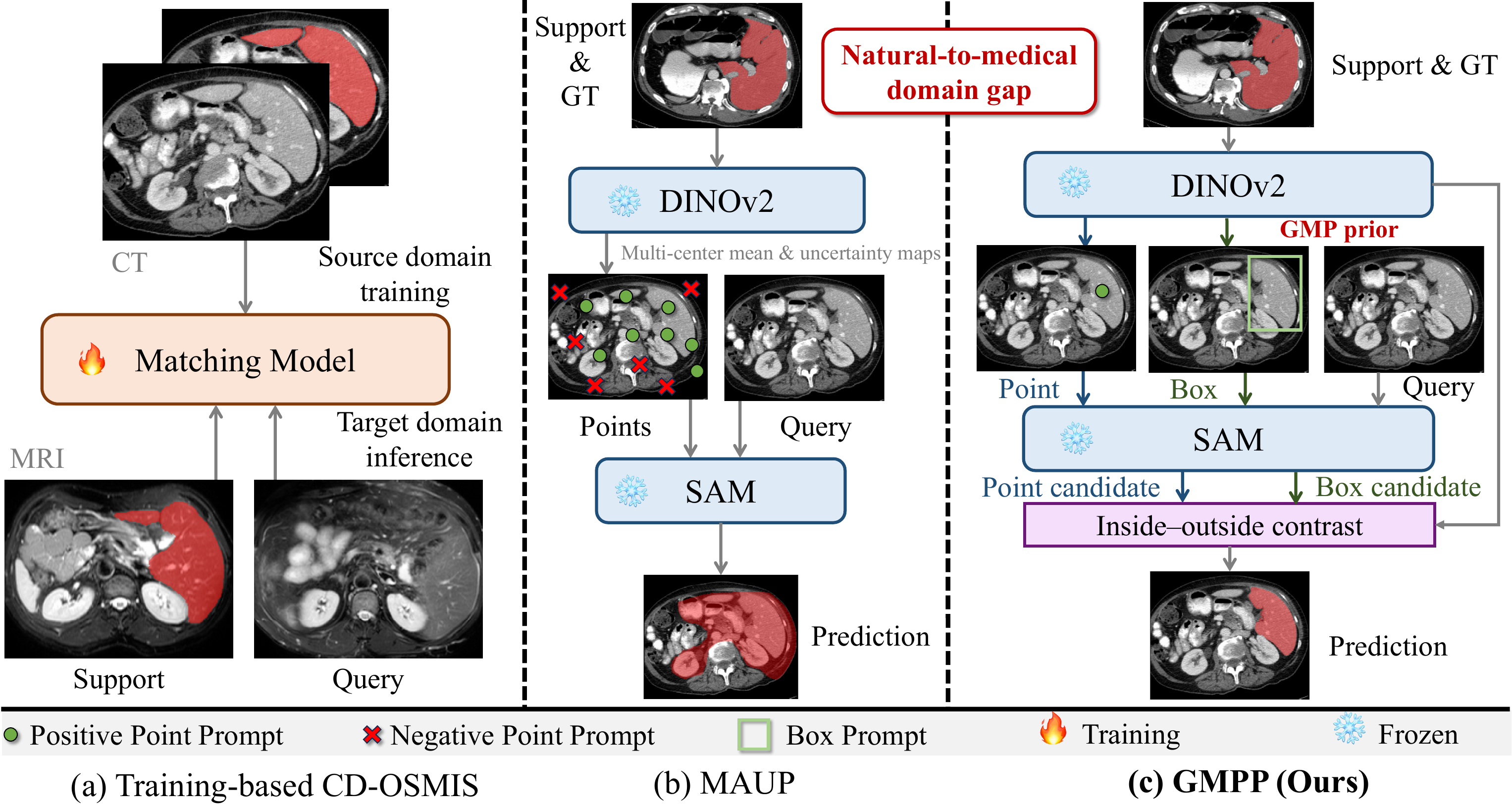}
    \caption{Comparison of CD-OSMIS paradigms. (a) Training-based methods require medical source-domain training. (b) MAUP~\cite{zhu2025maup} applies DINOv2~\cite{oquab2023dinov2} and SAM~\cite{mazurowski2023segment} with multi-center uncertainty-aware point prompting. (c) GMPP combines a geometry-aware multi-prototype (GMP) prior, independent point--box decoding, and inside--outside contrast selection.}
    \label{fig:intro}
\end{figure}

Most CD-OSMIS methods rely on medical source-domain training, using robust distribution alignment \cite{zhu2025robustemd}, frequency-aware matching \cite{bo2025famnet}, frequency--spatial prototype learning \cite{jia2026fscmnet}, dynamic semantic selection \cite{zhudsm2025}, or positional and shape priors \cite{XuBin_PSP_MICCAI2026}. Despite their effectiveness, these methods require representative source-domain data and learned adaptation modules. Vision foundation models offer a training-free alternative: DINOv2 \cite{oquab2023dinov2} provides transferable representations, SAM \cite{mazurowski2023segment} enables prompt-based mask generation, and MAUP \cite{zhu2025maup} combines them for training-free CD-OSMIS. However, their natural-image pretraining introduces a natural-to-medical domain gap, alongside appearance variations between medical support and query images. Effective transfer therefore requires support representations that capture anatomical heterogeneity and prompt selection that reconciles complementary point-localization and box-extent cues. Figure~\ref{fig:intro} compares these paradigms and motivates GMPP.

To address these issues, we propose \textbf{GMPP} (Geometry-Aware Multi-Prototype Prompting), a training-free framework built on frozen DINOv2 and SAM. GMPP fuses intermediate DINOv2 features and constructs adaptive regional prototypes through graph-assisted clustering and cluster-wise averaging of the original features. Their query similarities guide independent top-1 point and support-area-guided box prompts. After retaining the smallest multimask candidate for each prompt, inside--outside DINO contrast selects the final mask. The main contributions are:
\begin{itemize}
    \item We propose a training-free CD-OSMIS framework that requires no source-domain training, fine-tuning, or target-specific parameter tuning.
    \item We introduce geometry-aware multi-prototype support representations    and complementary point--box prompting, with DINO-based contrast for    candidate selection.
    \item Experiments on three public benchmarks demonstrate state-of-the-art    performance under a unified one-shot evaluation protocol.
\end{itemize}

\section{Methodology}
\subsection{Overview}
\begin{figure*}[tbp]
    \centering
    \includegraphics[width=\textwidth]{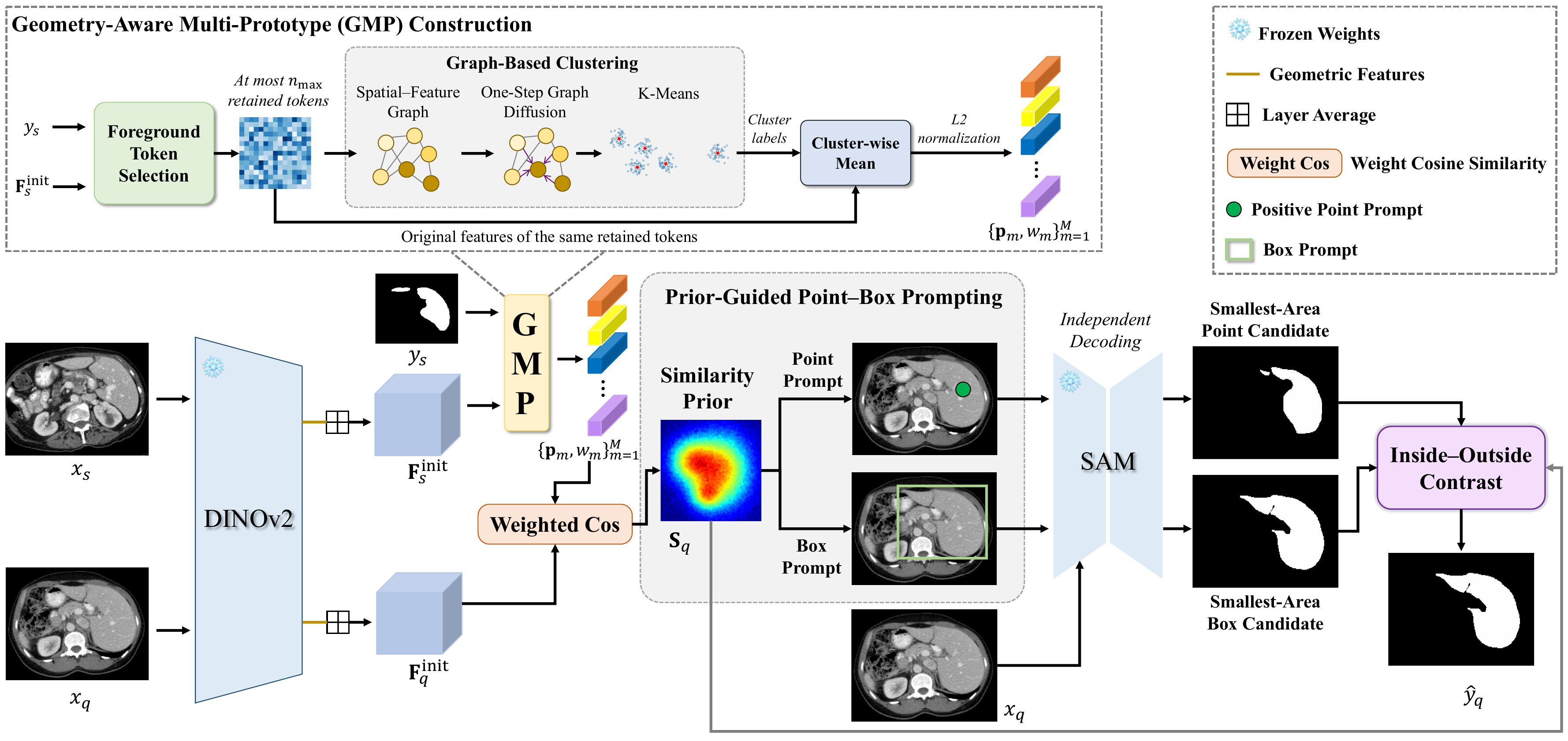}
    \caption{Overview of our proposed GMPP.}
    \label{fig:pipeline}
\end{figure*}

Given a support image $x_s$ with mask $y_s\in\{0,1\}^{H\times W}$ and a query image $x_q$, GMPP predicts $\hat{y}_q\in\{0,1\}^{H\times W}$ without training or fine-tuning. Frozen DINOv2 $\mathcal{E}(\cdot)$ extracts $\mathbf{F}_s^{\text{init}},\mathbf{F}_q^{\text{init}} \in\mathbb{R}^{C\times H_f\times W_f}$, while frozen SAM $\mathcal{S}(\cdot)$ performs mask decoding. As shown in Fig.~\ref{fig:pipeline}, GMPP constructs adaptive support prototypes using feature and spatial affinities, aggregates prototype--query similarities into a cluster-size-weighted prior, and independently decodes the resulting point and box prompts. The candidate with the highest inside--outside DINOv2 contrast is selected as $\hat{y}_q$.

\subsection{Geometry-Aware Multi-Prototype Construction}
Given the $\mathcal{E}(\cdot)$, let $\Phi_{\ell}(x)$ denote the spatially reshaped feature map from its $\ell$-th intermediate layer. For a selected layer set $\mathcal{L}$, each feature map is independently L2-normalized along the channel dimension. The fused representation is defined as
\begin{equation}
    \mathbf{F}^{\text{init}}(x)=\operatorname{Norm}\left(\operatorname{Resize}_{H_f\times W_f}
    \left[\frac{1}{|\mathcal{L}|}\sum_{\ell\in\mathcal{L}}
    \operatorname{Norm}(\Phi_{\ell}(x))
    \right]\right),
\end{equation}
where $\operatorname{Norm}(\cdot)$ denotes L2 normalization and $\operatorname{Resize}_{H_f\times W_f}(\cdot)$ denotes bilinear resizing. The support and query features are $\mathbf{F}_s^{\text{init}}=\mathbf{F}^{\text{init}}(x_s)$ and $\mathbf{F}_q^{\text{init}}=\mathbf{F}^{\text{init}}(x_q)$, respectively.

Based on $\mathbf{F}_s^{\text{init}}$, the GMP module constructs adaptive support prototypes using both feature similarity and spatial geometry. The support mask $y_s$ is resized to the feature resolution using nearest-neighbor interpolation, yielding $\bar{y}_s$. The support foreground coordinates are defined as
\begin{equation}
    \Omega_s=\{(u,v)\mid\bar{y}_s(u,v)=1\}, \qquad A=|\Omega_s|,
\end{equation}
where $A$ is the number of support foreground tokens. At most $n_{\max}$ tokens are uniformly retained for graph construction and clustering. Thus, the retained token number is $n=\min(A,n_{\max})$. For the $i$-th retained token, let $\mathbf{r}_i=(u_i,v_i)^{\top}$ denote its spatial coordinate and $\mathbf{z}_i=\mathbf{F}_s^{\text{init}}(:,u_i,v_i)\in\mathbb{R}^{C}$ its original, non-diffused feature. A token graph is constructed using nonnegative feature cosine similarity and spatial Gaussian proximity:
\begin{equation}
    a_{ij}=\max(0,\mathbf{z}_i^{\top}\mathbf{z}_j)
    \exp\left(-\frac{\|\mathbf{r}_i-\mathbf{r}_j\|_2^2}{2\sigma^2}\right).
\end{equation}
The neighbor number is $k_{\mathrm{nn}}=\min(n-1,\max(1,\lceil\log_2n\rceil))$, and $\sigma$ is estimated from the median positive $k_{\mathrm{nn}}$-th nearest-neighbor spatial distance. For each token, only its self-affinity and the affinities of its $k_{\mathrm{nn}}$ largest-affinity neighbors are retained. Let $\hat{a}_{ij}$ denote the sparsified affinity. After row normalization, one-step graph diffusion is performed:
\begin{equation}
    \bar{a}_{ij}=\frac{\hat{a}_{ij}}{\max\left(\sum_r\hat{a}_{ir},\epsilon\right)}, \qquad 
    \bar{\mathbf{z}}_i=\operatorname{Norm}\left(\sum_j\bar{a}_{ij}
    \mathbf{z}_j\right).
\end{equation}
KMeans partitions the diffused features $\{\bar{\mathbf{z}}_i\}_{i=1}^{n}$ into $K$ clusters, where
\begin{equation}
    K=\min\left\{n,\ P,\ \max\left(1,\left\lceil
    \frac{\sqrt{\max(1,A)}}{2}\right\rceil\right)\right\}.
\end{equation}
Here, $P$ is an upper bound on the cluster number rather than a fixed prototype number. Empty clusters are discarded, resulting in $M\leq K$ non-empty clusters $\{\mathcal{C}_m\}_{m=1}^{M}$. KMeans only provides cluster assignments, while each prototype is computed from the original features within the corresponding cluster:
\begin{equation}
    \mathbf{p}_m= \operatorname{Norm}\left(\frac{1}{|\mathcal{C}_m|}
    \sum_{i\in\mathcal{C}_m}\mathbf{z}_i \right), \qquad
    w_m=|\mathcal{C}_m|, \quad m=1,\ldots,M,
\end{equation}
where $w_m$ is the cluster-size weight. When $K=1$, the single prototype is the normalized mean of all support foreground tokens. The GMP module outputs $\{\mathbf{p}_m,w_m\}_{m=1}^{M}$.

\subsection{Query Similarity Prior and Point--Box Prompting}
For a query token $\mathbf{q}_{uv}=\mathbf{F}_q^{\text{init}}(:,u,v)$, its cosine similarity with $\mathbf{p}_m$ is $\mathbf{p}_m^{\top}\mathbf{q}_{uv}$. The prototype similarities are aggregated using normalized cluster-size weights:
\begin{equation}
    \alpha_m=\frac{w_m}{\sum_{r=1}^{M}w_r}, \qquad
    S_q(u,v)=\sum_{m=1}^{M}
    \alpha_m\mathbf{p}_m^{\top}\mathbf{q}_{uv},
\end{equation}
where $S_q\in\mathbb{R}^{H_f\times W_f}$ is the query similarity prior. The point prompt is derived from the global maximum of the prior:
\begin{equation}
    (u^{*},v^{*})=\arg\max_{(u,v)}S_q(u,v).
\end{equation}
The center of the selected feature cell is mapped to the query image and used
as a single positive point $\mathbf{t}_q$. For the box prompt, let $\Omega_q^{N}$ contain the query tokens with the $N$ highest values in $S_q$, where $N=A$ is determined by the support foreground-token count. The bounding box of all tokens in $\Omega_q^{N}$ is mapped to the query image without padding and is denoted as $B_q$. 

\begin{table*}[tbp]
  \centering
  \caption{Comparison of DSC scores (\%) on two abdominal datasets. The best and second-best results are \textbf{bold} and \underline{underlined}, respectively.}
  \label{tab:cross-modal}
  \resizebox{\textwidth}{!}{
  \begin{tabular}{l | l | c c c c c | c c c c c}
    \toprule
    \multirow{2}{*}{Method} & \multirow{2}{*}{Ref.} & \multicolumn{5}{c|}{\textbf{Abdominal MRI}} & \multicolumn{5}{c}{\textbf{Abdominal CT}} \\ 
    \cmidrule{3-12} 
    & & Liver & LK & RK & Spleen & Mean & Liver & LK & RK & Spleen & Mean\\
    \midrule                         
    SSL-ALP & TMI'22 & 70.74 & 55.49 & 67.43 & 58.39 & 63.01 & 71.38 & 34.48 & 32.32 & 51.67 & 47.46 \\
    ADNet & MIA'22 & 50.33 & 39.36 & 37.88 & 39.37 & 41.73 & 64.25 & 37.39 & 25.62 & 42.94 & 42.55 \\
    PATNet & ECCV'22 & 57.01 & 50.23 & 53.01 & 51.63 & 52.97 & 75.94 & 46.62 & 42.68 & 63.94 & 57.29 \\
    CATNet & MICCAI'23 & 44.58 & 43.67 & 50.27 & 46.34 & 46.21 & 54.52 & 41.73 & 40.24 & 45.84 & 45.60 \\
    RPT & MICCAI'23 & 49.22 & 42.45 & 47.14 & 48.84 & 46.91 & 65.87 & 40.07 & 35.97 & 51.22 & 48.28 \\
    IFA & CVPR'24 & 48.81 & 45.79 & 51.46 & 51.42 & 49.37 & 50.05 & 36.45 &  32.69 & 43.08 & 40.57 \\
    RobustEMD & AIIM'25 & 60.16 & 66.34 & 70.26 & 53.71 & 62.61 & 69.82 & 63.79 & 50.34 & 59.88 & 60.95 \\
    FAMNet & AAAI'25 & 73.01 & 57.28 & 74.68 & 58.21 & 65.79 & 73.57 & 57.79 & 61.89 & 65.78 & 64.75 \\
    MAUP & MICCAI'25 & \textbf{78.16} & 58.23 & 72.34 & 59.65 & 67.09 & \underline{78.25} & 59.41 & \textbf{71.80} & 60.38 & 67.46 \\
    DSM & TIP'25 & 72.94 & 61.59 & 69.52 & 59.00 & 65.76 & 77.69 & 56.60 & 56.45 & 59.63 & 62.59\\
    FSCMNet & JBHI'26 & 73.36 & 64.51 & 76.57 & 58.05 & 68.12 & 74.98 & 62.18 & 67.93 & 65.51 & 67.65 \\
    C-Graph & TMI'26 & 70.92 & \underline{73.69} & \underline{82.51} & \underline{64.18} & \underline{72.83}  & 69.60 & \textbf{70.00} & 63.95 & 65.23 & 67.20\\
    PSP & MICCAI'26 & 70.24 & 69.96 & 78.70 & 58.56 & 69.36 & 73.44 & 64.48 & \underline{69.17} & \underline{65.91} & \underline{68.25}\\
    \midrule
    \textbf{GMPP} & $-$ & \underline{76.14} & \textbf{81.69} & \textbf{85.88} & \textbf{75.11} & \textbf{79.70} & \textbf{81.45} & \underline{65.16} & 67.10 & \textbf{73.19} & \textbf{71.72} \\
    \bottomrule
  \end{tabular}
  }
\end{table*}

\begin{table}[tbp]
  \centering
  \caption{Comparison of DSC scores (\%) on cardiac dataset. The best and second-best results are \textbf{bold} and \underline{underlined}, respectively.}
  \footnotesize
  \setlength{\tabcolsep}{6pt}
    \label{tab:Cardiac}
  \begin{tabular}{l | l | c c c c}
    \toprule
    \multirow{2}{*}{Method} & \multirow{2}{*}{Ref.} & \multicolumn{4}{c}{\textbf{Cardiac-MRI}} \\ 
    \cmidrule{3-6} 
    & & LV-BP & LV-MYO & RV & Mean\\
    \midrule                         
    SSL-ALP & TMI'22 & 57.53 & 29.76 & 46.77 & 44.69 \\
    ADNet & MIA'22 & 68.33 & 55.68 & 51.79 & 58.60 \\
    PATNet & ECCV'22 & 56.39 & 26.64 & 25.91 & 36.31 \\
    CATNet & MICCAI'23 & 65.11 & 52.14 & 42.83 & 53.36 \\
    RPT & MICCAI'23 & 63.71 & 55.41 & 52.44 & 57.19 \\
    IFA & CVPR'24 & 42.48 & 40.59 & 36.78 & 39.95 \\
    RobustEMD & AIIM'25 & 49.72 & 48.60 & 47.66 & 48.66 \\
    FAMNet & AAAI'25 & 61.18 & 52.98 & 54.65 & 56.27 \\
    MAUP & MICCAI'25 & 67.73 & 54.10 & 58.61 & 60.15 \\
    DSM & TIP'25 & 67.50 & \textbf{61.14} & 51.63 & 60.09 \\
    FSCMNet & JBHI'26 & \underline{73.20} & \underline{58.71} & \underline{61.00} & \underline{64.30} \\
    C-Graph & TMI'26 & 62.33 & 58.35 & 57.55 & 59.41 \\
    PSP & MICCAI'26 & 62.87 & 52.30 & 55.08 & 56.75 \\
    \midrule
    \textbf{GMPP} & $-$ & \textbf{75.89} & 51.52 & \textbf{65.69} & \textbf{64.37} \\
    \bottomrule
  \end{tabular}
\end{table}
\subsection{Independent Decoding and Contrast Selection}
The $\mathcal{S}(\cdot)$ encodes $x_q$ once and shares the resulting image embedding between two independent prompt-decoding processes:
\begin{equation}
    E_q=\mathcal{S}_{\mathrm{img}}(x_q), \quad
    \left\{(Y_r^{\pi},L_r^{\pi})\right\}_{r=1}^{R}
    =\mathcal{S}_{\mathrm{mask}}(E_q,\mathcal{P}_{\pi}),
    \qquad \pi\in\{\mathrm{pt},\mathrm{box}\},
\end{equation}
where $\mathcal{S}_{\mathrm{img}}$ and $\mathcal{S}_{\mathrm{mask}}$ denote the SAM image encoder and mask decoder, respectively, $E_q$ is the query image embedding, and $R$ is the number of candidates produced by multimask decoding. The prompt inputs are $\mathcal{P}_{\mathrm{pt}}=\mathbf{t}_q$ and $\mathcal{P}_{\mathrm{box}}=B_q$. $Y_r^{\pi}$ and $L_r^{\pi}$ denote the $r$-th binary mask candidate and its corresponding low-resolution logits, respectively. For each prompt type, only the smallest-area candidate is retained:
\begin{equation}
    r_{\pi}^{*}=\arg\min_r |Y_r^{\pi}|, \qquad
    (\widetilde{Y}^{\pi},\widetilde{L}^{\pi})
    =(Y_{r_{\pi}^{*}}^{\pi},L_{r_{\pi}^{*}}^{\pi}),
\end{equation}
where $|Y_r^{\pi}|$ denotes the foreground area, $r_{\pi}^{*}$ is the index of the retained candidate, and $\widetilde{Y}^{\pi}$ and $\widetilde{L}^{\pi}$ are its binary mask and low-resolution logits, respectively.

To compare the two retained candidates, $S_q$ is bilinearly resized to the query image resolution, yielding $\widetilde{S}_q$. Each candidate is scored by
\begin{equation}
    J(\widetilde{Y}^{\pi})=
    \operatorname{Mean}_{(u,v)\in\widetilde{Y}^{\pi}}
    \left[\widetilde{S}_q(u,v)\right]
    -
    \operatorname{Mean}_{(u,v)\notin\widetilde{Y}^{\pi}}
    \left[\widetilde{S}_q(u,v)\right],
\end{equation}
$J(\cdot)$ measures the inside--outside contrast. Its two terms compute the mean prior responses within the candidate foreground and background, respectively; a higher score indicates better agreement with the prior. Final prompt type is
\begin{equation}
    \pi^{*}=
    \arg\max_{\pi\in\{\mathrm{pt},\mathrm{box}\}}
    J(\widetilde{Y}^{\pi}),
\end{equation}
where $\pi^{*}$ denotes the selected prompt type, whose logits $\widetilde{L}^{\pi^{*}}$ are used for the final prediction. Finally, the selected logits are bilinearly resized to the query resolution and thresholded at zero:
\begin{equation}
    \hat{y}_q=
    \mathbb{I}\left[
    \operatorname{Resize}_{H\times W}
    (\widetilde{L}^{\pi^{*}})>0
    \right],
\end{equation}
where $\mathbb{I}[\cdot]$ is the indicator function applied element-wise.
\begin{table}[tbp]
  \centering
  \begin{minipage}[t]{0.48\linewidth}
    \centering
    \caption{Ablation study on Abd-CT in terms of DSC scores (\%).}
    \label{tab:ablation_compo}
    \footnotesize
    \setlength{\tabcolsep}{3pt}
    \begin{tabular}{lc}
    \toprule
    Variant & DSC \\
    \midrule
    Point-only & 66.08 \\
    Box-only & 63.63 \\
    w/o graph diffusion & 70.78 \\
    w/o multi-layer fusion & 59.59 \\
    \textbf{Full} & \textbf{71.72} \\
\bottomrule
\end{tabular}
  \end{minipage}
  \hfill
  \begin{minipage}[t]{0.48\linewidth}
    \centering
    \caption{Effect of $P$ on Abd-CT in terms of DSC scores (\%). }
    \label{tab:prototype_cap}
    \footnotesize
    \setlength{\tabcolsep}{3pt}
    \begin{tabular}{lcc}
    \toprule
    $P$ & Range of $M$ & DSC \\
    \midrule
    2  & $[2,2]$   & 71.16 \\
    4  & $[3,4]$   & 71.33 \\
    8  & $[3,8]$   & 71.66 \\
    16 & $[3,13]$  & \textbf{71.72} \\
    32 & $[3,13]$  & \textbf{71.72} \\
    \bottomrule
    \end{tabular}
  \end{minipage}
\end{table}

\begin{figure*}[htbp]
    \centering
    \includegraphics[width=\textwidth]{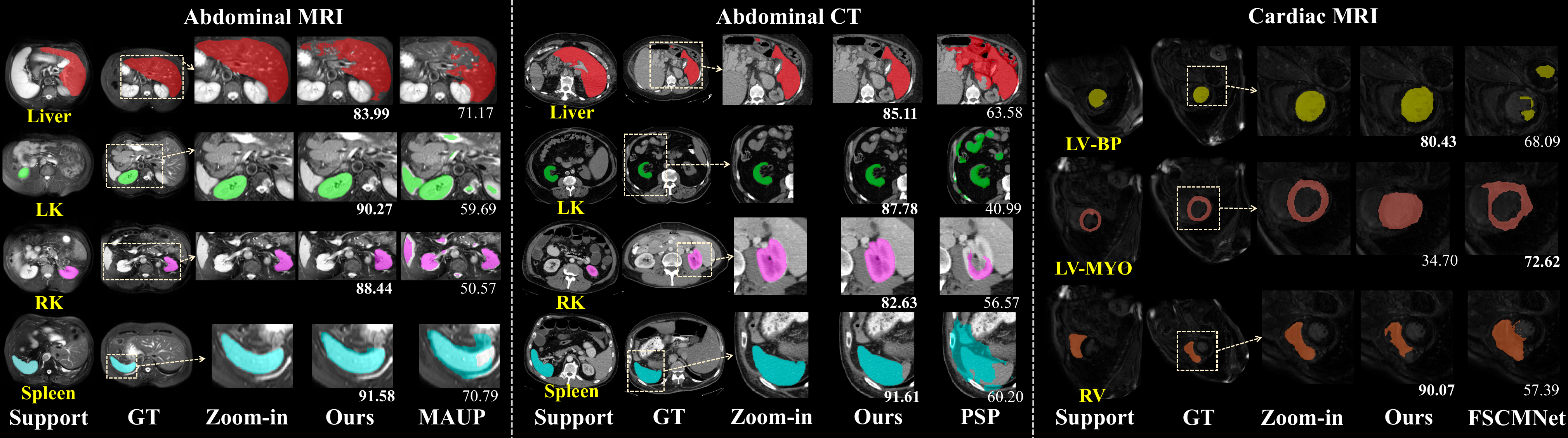}
    \caption{Qualitative comparison with competitive methods on three datasets. Sample-wise DSC scores (\%) are shown at the bottom right, with the best score in \textbf{bold}.}
    \label{fig:results}
\end{figure*}

\section{Experiments}
\subsection{Datasets and Implementation Details}
\textbf{Datasets}. We evaluate GMPP on three public medical datasets. Abd-MRI contains 20 T2-SPIR abdominal MRI volumes from the CHAOS challenge~\cite{kavur2021chaos}, while Abd-CT comprises 20 abdominal CT volumes from the BTCV challenge~\cite{landman2015miccai}. Cardiac-MRI includes 45 cases from the MyoPS 2025 dataset of the CARE challenge~\cite{zhuang2019multivariate,qiu2023myops,ding2023aligning}. The abdominal experiments focus on the liver, left kidney (LK), right kidney (RK), and spleen, whereas the cardiac experiments consider the left ventricular blood pool (LV-BP), left ventricular myocardium (LV-MYO), and right ventricle (RV).

\noindent\textbf{Implementation Details}. GMPP is implemented in PyTorch and evaluated on an NVIDIA RTX 3090 GPU using DINOv2-ViT-L/14 and SAM-ViT-H. We set $\mathcal{L}=\{-6,-8,-10\}$, $n_{\max}=1024$, $P=16$, and use four KMeans initializations. Following \cite{jia2026fscmnet}, all experiments adopt five-fold 1-way 1-shot evaluation. Slice-wise predictions are stacked into 3D volumes and evaluated against volumetric ground truth using per-structure and mean Dice similarity coefficients (DSC).

\subsection{Ablation Studies}
\textbf{Effect of Each Module}. We ablate GMPP on Abd-CT (Table~\ref{tab:ablation_compo}). Point-only and Box-only retain the same features and GMP prototypes but use a single prompt, thereby removing cross-prompt contrast selection. Without graph diffusion, KMeans directly clusters the original foreground tokens; without multi-layer fusion, only the final DINOv2 layer is used. All other components remain unchanged. Removing multi-layer fusion causes the largest performance drop, while both single-prompt variants underperform the full model, supporting the complementarity of point localization and box-based extent estimation. Graph diffusion also improves the DSC from 70.78\% to 71.72\%.

\noindent \textbf{Effect of the Maximum Prototype Cap}. For each support block, the prototype number $M$ is an integer, and Table~\ref{tab:prototype_cap} reports its range across all support blocks. Increasing $P$ allows more prototypes until the area-based adaptive rule becomes the limiting factor. Both the prototype range and segmentation performance saturate at $P=16$, with $P=32$ producing identical results. This confirms that further increasing the cap does not introduce additional prototypes or affect performance.

\subsection{Quantitative and Qualitative Results}
\textbf{Quantitative Results}.We compare GMPP with competitive methods:
SSL-ALP~\cite{9709261}, ADNet~\cite{HANSEN2022102385}, PATNet~\cite{lei2022cross}, CATNet~\cite{lin2023few}, RPT~\cite{zhu2023few}, IFA~\cite{nie2024cross}, RobustEMD~\cite{zhu2025robustemd}, FAMNet~\cite{bo2025famnet}, MAUP~\cite{zhu2025maup}, DSM~\cite{zhudsm2025}, FSCMNet~\cite{jia2026fscmnet}, C-Graph~\cite{bo2025CGraph}, and PSP~\cite{XuBin_PSP_MICCAI2026}. For the abdominal datasets, results are collected from the reports of  \cite{jia2026fscmnet,zhu2025maup,bo2025CGraph,XuBin_PSP_MICCAI2026}. For Cardiac-MRI, available results are quoted from \cite{jia2026fscmnet}, while MAUP, C-Graph, DSM, and PSP are reproduced under the same experimental setting. As shown in Table~\ref{tab:cross-modal}, GMPP achieves the highest mean DSC on both abdominal datasets. On Abdominal MRI, it reaches 79.70\%, exceeding the second-best C-Graph by 6.87 points, with the best results for LK, RK, and spleen. On Abdominal CT, GMPP obtains 71.72\%, outperforming the second-best PSP by 3.47 points and achieving the highest scores for liver and spleen. These results demonstrate its effectiveness under cross-modality anatomical and appearance variations.On Cardiac-MRI (Table~\ref{tab:Cardiac}), GMPP achieves the highest scores for LV-BP and RV and marginally improves the mean DSC to 64.37\%. However, its LV-MYO performance is substantially lower than that of DSM, indicating that the overall improvement is mainly driven by LV-BP and RV rather than uniform gains across all structures.

\noindent\textbf{Qualitative Results}. Figure~\ref{fig:results} presents
qualitative comparisons on all three datasets. On Abd-MRI, the comparison with MAUP illustrates the advantage of our prompting strategy, while the Abd-CT results and cardiac LV-BP and RV cases visually corroborate the quantitative findings. The LV-MYO failure case reveals a limitation of GMPP: a single point and box may inadequately localize and cover non-convex anatomy, resulting in inaccurate segmentation. Although complex structure-specific priors or prompting rules could address such cases, they would conflict with our goal of maintaining a simple, general, and training-free framework.
\section{Conclusion}
In this paper, we presented GMPP, a training-free CD-OSMIS framework built on frozen DINOv2 and SAM. GMPP integrates geometry-aware adaptive support prototypes, complementary point--box prompting, and DINO-based contrast selection to capture heterogeneous support evidence and reconcile localization and extent cues without additional learned adaptation modules. Experiments on three public benchmarks demonstrate state-of-the-art overall performance under a unified one-shot evaluation protocol, confirming the potential of frozen foundation models for cross-domain medical image segmentation. Future work will explore lightweight adapters to further enhance cross-domain feature alignment and prompt reliability with minimal parameter and computational overhead, rather than relying on complex prior designs.
    

\begin{credits}
\subsubsection{\ackname} This work was supported in part by the National Natural Science Foundation of China under Grants 62331001, 82371980, the Joint Fund of the Science and Technology R\&D Program of Henan under Grant 235200810031,  and the Jing-Jin-Ji Incorporation Project of the Natural Science Foundation of Hebei Province under Grant H2024202009.

\subsubsection{\discintname}
All authors declare that they have no conflicts of interest.
\end{credits}

%
%
%
\bibliographystyle{splncs04}
\bibliography{mybibliography}
\end{document}